\documentclass[10pt,conference]{IEEEtran}

\usepackage[T1]{fontenc}            
\usepackage[utf8]{inputenc}         
\usepackage{microtype}              
\usepackage[scaled=.8]{beramono}    
\usepackage[abbreviations]{foreign} 
\usepackage{hyperref}               
\usepackage{balance}                
\usepackage{amsmath,amssymb}
\usepackage{graphicx}
\usepackage{booktabs}
\usepackage{multirow}   
\usepackage{xcolor}
\usepackage{url}
\usepackage{balance}
\usepackage{enumitem}
\usepackage{algorithm}
\usepackage{algorithmic}
\usepackage{tikz}
\usepackage{mdframed}
\usepackage{cleveref}               

\usetikzlibrary{arrows.meta, positioning, fit}

\newcommand{\finding}[1]{\begin{mdframed}[backgroundcolor=black!5, topline=false, rightline=false,  leftline=true, bottomline=false,  linewidth=2pt, linecolor=black!70, nobreak=false, innertopmargin=4pt, innerbottommargin=4pt, skipabove=4pt, skipbelow=4pt, innerleftmargin=4pt, innerrightmargin=4pt]\noindent{#1}\end{mdframed}}

\begin{document}

\title{From Retrieval to Prompt Construction: \\
Diagnosing Information Loss in Single-Pass Bug Fixing}

\author{
\IEEEauthorblockN{
Asma Ben Ali\IEEEauthorrefmark{1},
Romain Robbes\IEEEauthorrefmark{1},
Thomas Dégueule\IEEEauthorrefmark{1}
}
\IEEEauthorblockA{\IEEEauthorrefmark{1}
Univ. Bordeaux, CNRS, LaBRI, UMR 5800, Bordeaux, France\\
\{asma.ben-ali, romain.robbes, thomas.degueule\}@u-bordeaux.fr
}
}

\maketitle

\begin{abstract}
Repository-level bug fixing aims to generate a correct patch within the context of a specified repository. Unlike existing agentic systems that issue tens of LLM calls per instance, single-pass bug fixing retrieves code context once, invokes the model once, and emits one patch, which can be much cheaper. Effective single-pass approaches need the right context: we present a diagnostic study of retrieval design for single-pass LLM-based bug fixing. We use this diagnostic to evaluate a single-pass approach that leverages static analysis and ranking to retrieve code entities. Finally, we evaluate our single-pass approach on SWE-bench Verified, with promising early results. 

\end{abstract}

\section{Introduction}\label{sec:intro}


Agent based systems currently achieve the strongest results in repository-level bug fixing by using test feedback and running multiple LLM calls to explore the codebase.
However, this performance comes with a high computational and financial cost \cite{bai2026agents, hu2026analyzing}. 
This reality motivates research to reduce the cost of coding agents. Several approaches have emerged to do so, ranging from prompt compaction \cite{jiang2023llmlingua} to reduced pipelines \cite{agentless2024}, and trajectory reduction \cite{xiao2026reducing}.

In this work, we explore the potential and the limits of a single-pass pipeline. A single-pass pipeline retrieves code once, calls the model once, and returns one patch; this can be much cheaper. Because nothing afterwards can correct the result, the prompt is our only control: every piece of code that the fix needs but the prompt lacks is a missed opportunity.

While LLMs have demonstrated impressive capabilities in code generation tasks, their performance is often reduced when applied to repository level bug fixing. This challenge comes from two joint factors: the first is the constrained context window and the second is the loss of necessary code elements during prompt construction. Essentially, prompt construction is a retrieval problem.

To address this issue, we first build a diagnostic pipeline to measure the performance of prompt construction independently of an LLM. We measure the recall of gold entities (those actually changed in the patch) in a given prompt. 

We also define a retrieval approach that uses static analysis and ranking to select entities to include in the prompt. We compare our retrieval approach to baselines and do so in the unlimited setting, and under several token budgets (from 4k to 1M tokens). 

Finally, we evaluate the effectiveness of single-bug fixing using our retrieval approach on SWE-bench Verified \cite{openai2024swebenchverified}. We evaluate two low-cost open-weight LLMs, and compare variants of our approach to a BM25 retrieval baseline. These preliminary results show the early potential of our approach, and that there is room for improvement. In particular we observe that prompt recall appears to be linked to final SWEbench performance.
Table~\ref{tab:comparison} compares our diagnostic study with existing representative approaches.


\begin{table}[t]
\centering
\caption{Comparison with existing repository-level bug-fixing approaches.}
\label{tab:comparison}
\setlength\tabcolsep{3pt}
\footnotesize
\begin{tabular}{lcccc}
\toprule
Method & Retrieval & Prompt & Multi-level & Single LLM \\
 & Focus & Construction & Coverage & Query \\
\midrule
Agentless~\cite{agentless2024}   & \(\checkmark\) & \(\times\) & \(\times\) & \(\times\) \\
SWE-Fixer~\cite{swefixer2025}    & \(\checkmark\) & \(\times\) & \(\times\) & \(\checkmark\) \\
RepoScope~\cite{reposcope2026}   & \(\checkmark\) & \(\checkmark\) & \(\times\) & \(\checkmark\) \\
\textbf{Ours (Diagnostic)}       & \(\checkmark\) & \(\checkmark\) & \(\checkmark\) & \(\checkmark\) \\
\bottomrule
\end{tabular}
\end{table}








\section{Preliminaries}\label{sec:preliminaries}

\subsection{Motivation Example}

In programming languages, the relationships between code elements (such as classes, methods/functions, and attributes) hold rich structural semantics that are vital for understanding code. These relationships include call relationships, structural and type dependency relationships, and import relationships, to name a few. Fixing a bug requires information about the repository containing the issue, a description of the issue itself as reported by a developer, and a model used to generate the patch. For real-world applications, this context often exceeds typical LLM context window sizes. Even when the context is large enough, LLMs often get lost in such massive amounts of data~\cite{liu2024lost}, and such large inputs are expensive to proceed. What truly matters is not just having more context, but having the right context.

Consider the example of \texttt{astropy\_\_astropy-12907}, an instance from the SWE-bench Verified benchmark, shown in \Cref{fig:overview}. The issue text reports a wrong \texttt{separability\_matrix} for nested compound models. A standard RAG approach retrieves code based on this text. It might successfully retrieve similar functions related to \texttt{separability\_matrix}, but these are not the root cause of the bug. The reference gold patch, \ie the patch that solves the issue, instead changes one line inside \texttt{\_cstack}, a function that the issue text never references. Because the RAG retriever cannot exploit the structure of the code and the call-graph context, it feeds the LLM misleading similar functions and inaccurate callees, pushing the model to generate a wrong patch.


\begin{figure}[htbp]
\centering
\includegraphics[width=\columnwidth]{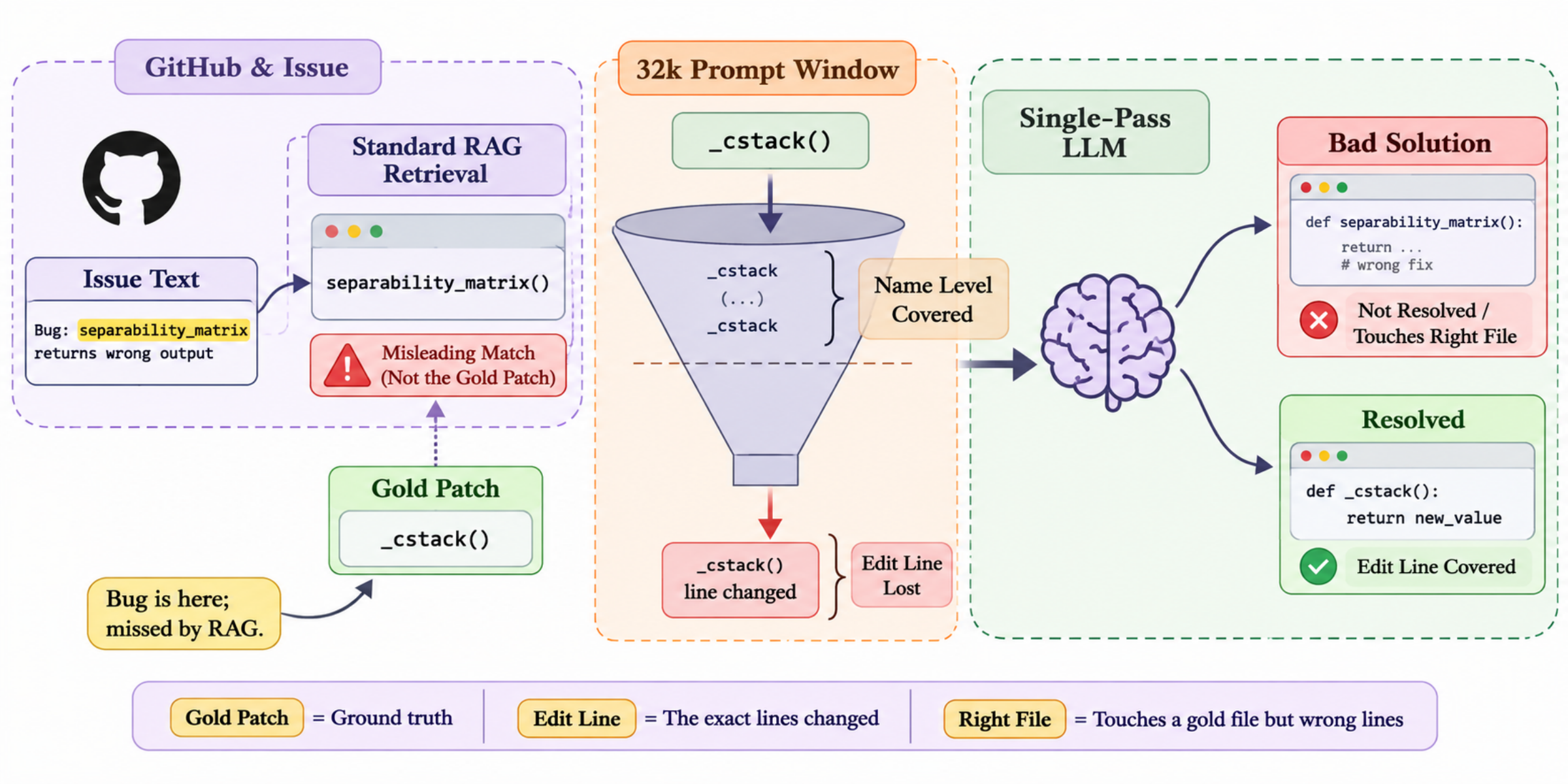}
\caption{Motivating example: retrieving the right name but losing the exact edit line. The example astropy\_\_astropy-12907 is from SWE-bench Verified.}
\label{fig:example}
\end{figure}





\subsection{Definitions}

To measure this information loss in this work, we define a few key terms.

The \textit{gold set} is the ground truth. It references the items that exist in the gold patches. Across the 500 instances in SWE-bench Verified, the gold set contains 3004 items (2383 code symbols and 621 files) and exactly 1599 edit lines (the specific lines changed in the gold patch). We measure how much of the gold set actually makes it into the prompt using three coverage levels defined in Table~\ref{tab:levels}.

\begin{table}[tb]
\centering
\caption{The three coverage levels: name, definition, and edited line.}
\label{tab:levels}
\setlength\tabcolsep{3pt}
\footnotesize
\begin{tabular}{p{0.13\columnwidth}p{0.33\columnwidth}p{0.33\columnwidth}}
\toprule
Level & Counts as covered when & Failure modes \\
\midrule
Name       & the gold name occurs in the prompt         & other uses of the name and aliased symbols \\
Definition & its \texttt{def} or \texttt{class} line is shown & only the header is shown, not the body \\
edited line  & the edited lines are inside a shown snippet & strictest level \\
\bottomrule
\end{tabular}
\end{table}

A prompt is \textit{complete} if it holds all the gold items for a specific instance at a given level. We rely on this definition of completeness to test whether providing a complete prompt is actually associated with a correct bug fix (Section~\ref{sec:rq3}). An instance is \textit{resolved} if the generated patch is applied cleanly and passes all tests. When a patch fails to resolve the issue, we check if it at least touches the right file, \ie if the patch modified a file that is modified in the gold patch. This does not mean that the model changed the correct lines.




\section{Approach}\label{sec:approach}
\begin{figure*}[htbp]
\centering
\includegraphics[width=0.85\textwidth]{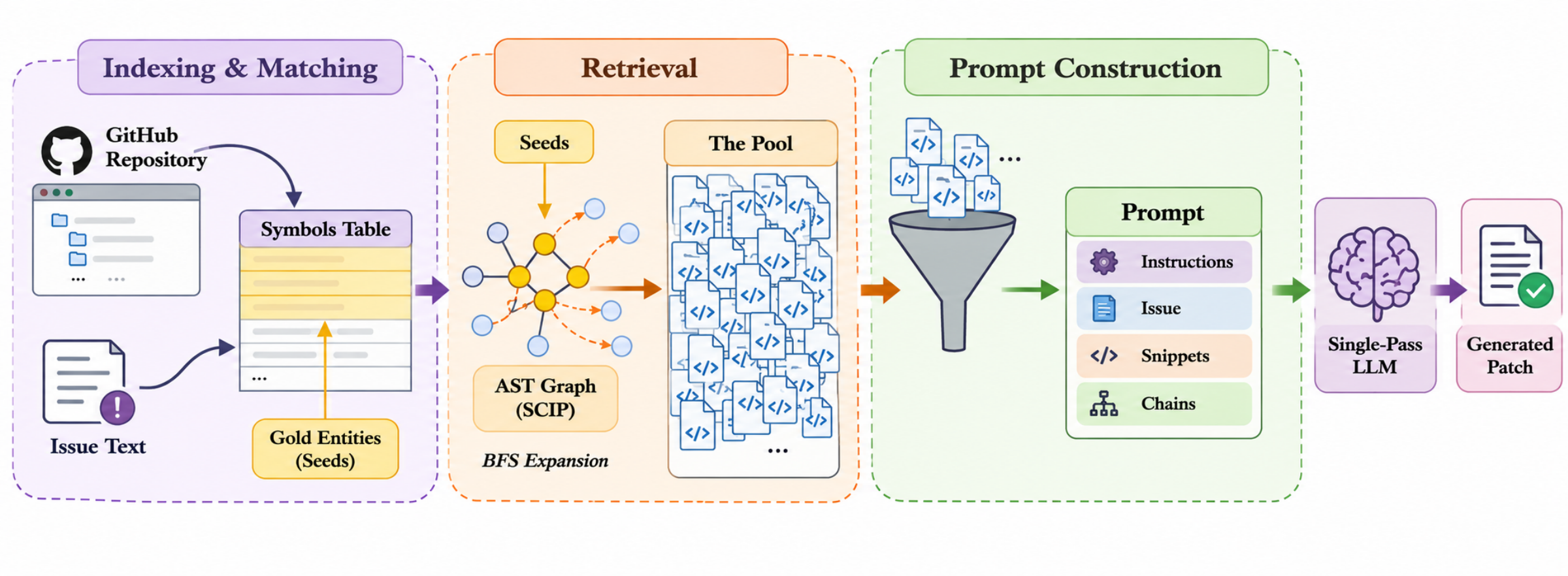}
\caption{Overview of our single-pass diagnostic pipeline.}
\label{fig:overview}
\end{figure*}
\subsection{Overview}
From the observations of \Cref{sec:preliminaries}, we propose an approach leveraging a static analysis tool with budgeting-aware context for repository-level bug fixing with a single-pass model call. As illustrated in \Cref{fig:overview}, our approach includes the explicit and implicit code elements that can participate in fixing the issue using only the issue text that the user reports after seeing the error in the LLM's prompt. The pipeline extracts entities from the issue, expands them through the repository call graph, constructs the prompt with the best-ranked snippets into a fixed-size window, and calls the model once. It follows the standard RAG paradigm, which consists of three stages: indexing, retrieval, and generation. 

In the indexing stage, we index the repository and match the issue to a symbol table. This table forms the foundation for expanding the call graph without limits and packing the retrieved snippets and files into the prompt. Additionally, we used snippet segmentation without truncation to preserve the meaning of the snippets. In the retrieval stage, we perform both retrieval and call chain prediction to obtain two types of contextual information from the index. Together, these form a multi-view context representation. In the generation stage, we design a serialization algorithm to reconstruct the extracted retrieved snippets and call chains based on their importance by ranking them while ensuring the elimination of duplicate snippets. Then we construct the prompt to systematically integrate all the context types. The final prompt is fed into the LLM to produce a patch that resolves the issue

\subsection{Stage 1: Indexing, matching and ranking}

For each repository, we parse it using static code analysis tools to construct a symbol table. We record every function and class with its qualified name, signature, file, and line range. We also record every call from one function to another. For this, we use the Syntax Code Intelligence Protocol (SCIP)~\cite{scip} and complement it with the Abstract Syntax Tree (AST). We refer to any extracted code element as a symbol. When a symbol's name or file is mentioned in the issue text, it enters the candidate set E(x) as a candidate entity. A symbol enters the candidate set E(x) or becomes a gold entity if its name appears as a word in the issue text or if its file is mentioned there. On average, this gives 23.5 candidates per instance in SWE-bench Verified (at most 95). We rank them with
\begin{equation}
  \mathrm{score}(e)=\sigma\!\Bigl(b+\sum_{i=1}^{22} w_i f_i(e)\Bigr).
  \label{eq:entity}
\end{equation}
Where $e$ is the gold entity, $b$ is the bias term, $wi$ is the weight of the $i$th feature, and $fi(e)$ is the feature value. The function $\sigma$ is the sigmoid function. The 22 features $fi$ describe how the symbol is mentioned and what its table entry looks like. We set these weights by hand to keep the pipeline fast and interpretable, but we discuss this choice compared to fitted L2 logistic regression in Section~\ref{sec:disc}. Handset weights perform comparably better on our diagnostic because the training set is small (500 instances) and the features are highly correlated.

\begin{table}[t]
\centering
\caption{Entity scoring: the 22 features and their weights (bias $-3.0$)}
\label{tab:entity-weights}
\footnotesize
\begin{tabular}{@{}p{2.2cm} p{4.3cm} r@{}}
\toprule
Feature & Definition & Weight \\
\midrule
log\_freq       & $\log$ of the number of mentions in the issue text & $+0.60$ \\
first\_pos      & $1-$ relative offset of the first mention & $+0.40$ \\
in\_first\_line & first mention is in the first line & $+0.40$ \\
exact\_case     & mentioned with the exact case of the name & $+0.80$ \\
ctx\_backtick   & mention is enclosed in backticks & $+1.20$ \\
ctx\_call       & mention is followed by \texttt{(} & $+0.80$ \\
ctx\_dotted     & mention is a dotted component (path contains \texttt{/} for files) & $+0.50$ \\
ctx\_code\_block& mention is inside a code block & $+0.60$ \\
shape\_snake    & name is \texttt{snake\_case} & $+1.20$ \\
shape\_camel    & name is \texttt{CamelCase} & $+1.20$ \\
shape\_dunder   & name is a dunder (\texttt{\_\_x\_\_}) & $+0.80$ \\
shape\_upper    & name is \texttt{UPPER\_CASE} & $+0.30$ \\
log\_len        & $\log$ of the name length & $+0.50$ \\
is\_stop        & name is a keyword or stop word & $-2.00$ \\
is\_generic     & name is a generic identifier & $-1.00$ \\
log\_callers    & $\log(1+\text{number of callers})$ & $-0.10$ \\
kind\_class     & entity is a class & $+0.40$ \\
kind\_exception & entity is an exception & $+0.60$ \\
kind\_function  & entity is a function or method & $\phantom{+}0.00$ \\
kind\_file      & entity is a file & $+0.80$ \\
is\_test\_file  & defined in a test file & $-0.30$ \\
is\_doc\_file   & defined in a documentation file & $-0.60$ \\
\bottomrule
\end{tabular}
\end{table}

The 22 features are grouped into two categories. \emph{Mention features}  capture how the issue text refers to the symbol. For example, a symbol followed by an opening parenthesis is likely a function call. \emph{Entry features} describe the symbol's definition. For example, \texttt{snake\_case} and \texttt{CamelCase} shapes help distinguish between variables, functions, and classes. We also include the AST node kind (class, function, exception, or file) as a categorical feature.


The design of these 22 features comes from the structural properties of Python and the linguistic patterns of GitHub issues, since SWE-bench Verified is composed of 500 Python instances coming from GitHub repositories. Because Python relies on specific naming features such as Snake\_case, Camel\_case and dunder names (Table~\ref{tab:entity-weights}), these act as strong
signals to distinguish between variables, standard functions, classes, and special methods. We chose to set the weights by hand for two reasons. First, a fitted model would require a large training set. Second, the hand-set weights keep the pipeline interpretable and fast, which is essential for a single-pass tool. We provide a deeper discussion on the implications of this Python-centric design and the choice of the hand-set weights in section ~\ref{sec:disc}.


\subsection{Stage 2: Retrieving via the call graph}

Given the table of symbols, we construct the call graphs using SCIP and AST, and every ranked entity becomes a seed. For each seed, we extract its full definition. Then we expand the call graph breadth-first. Every function called by a seed is taken into consideration. Then every function those functions call is taken into consideration as well, recursively. This process builds the call chains originating from each seed. We continue this process until we reach the repository's full call-graph closure. As a result, the retrieval holds 540.4 snippets and about 1.8M tokens on average per instance. When a name has several definitions, the seed returns only one. 


\subsection {Stage 3: Prompt construction}
To fit the retrieved code into a limited token budget, we score every snippet retrieved using this equation:

\begin{equation}
  \mathrm{score}(s)=\sigma\!\Bigl(b+\sum_{i=1}^{17} v_i g_i(s)\Bigr).
  \label{eq:snippet}
\end{equation}

Here $s$ is the candidate snippet, $b$ is the bias term, $v\_i$ is the fitted weight of the $i$-th feature, and $g\_i(s)$ is the feature value. The 17 features $g\_i$ capture the rank of the snippet, its agreement with the issue text, and simple priors (Table~\ref{tab:snippet_features}).

\begin{table}[t]
\centering
\caption{Snippet scoring features and their weights(bias $-2.0$)}
\label{tab:snippet_features}
\setlength\tabcolsep{3pt}
\footnotesize
\begin{tabular}{lrlr}
\toprule
\multicolumn{2}{c}{Raises the score (\(+v_i\))} & \multicolumn{2}{c}{Lowers the score (\(-v_i\))} \\
\cmidrule(lr){1-2}\cmidrule(lr){3-4}
Feature & \(v\) & Feature & \(v\) \\
\midrule
Path overlap         & \(+3.21\) & Log \#file snippets & \(-3.37\) \\
Relative score       & \(+3.16\) & Raw score           & \(-0.48\) \\
Whole module         & \(+1.66\) & In docs             & \(-0.24\) \\
Inverse seed rank    & \(+0.97\) & Name in issue       & \(-0.01\) \\
File of top seed     & \(+0.65\) &                     &     \\
Code overlap         & \(+0.54\) &                     &     \\
Seed probability     & \(+0.48\) &                     &     \\
File noisy-OR        & \(+0.48\) &                     &     \\
File in issue        & \(+0.25\) &                     &     \\
Is seed              & \(+0.24\) &                     &     \\
Stopword name        & \(+0.24\) &                     &     \\
Log \#lines          & \(+0.23\) &                     &     \\
In tests             & \(+0.18\) &                     &     \\
\bottomrule
\end{tabular}
\end{table}

We build the prompt from the top of the ranking down. Instruction and issue text come first and count against the budget. The rest is split 80\% to snippets and 20\% to call chains. Algorithm~\ref{alg:prompt} details the construction steps.

\begin{algorithm}[t]
\caption{Best-First prompt construction with enforced 80/20 split}
\label{alg:prompt}
\small
\begin{algorithmic}[1]
\REQUIRE Ranked snippets $S$ (desc.\ score), ranked call chains $C$ (desc.\ score),
         token budget $B$, template $T$
\ENSURE Prompt $p$
\STATE $p \leftarrow$ Initialize with $T$ (instructions, issue)
\STATE $B_{\text{rem}} \leftarrow B - \text{token\_count}(p)$
\STATE $B_{\text{snip}}  \leftarrow \lfloor 0.8 \cdot B_{\text{rem}} \rfloor$      \COMMENT{snippet slice cap}
\STATE $B_{\text{chain}} \leftarrow B_{\text{rem}} - B_{\text{snip}}$               \COMMENT{chain slice cap (= 20\%)}
\STATE $B_{\text{snip}}^{\text{rem}}  \leftarrow B_{\text{snip}}$
\STATE $B_{\text{chain}}^{\text{rem}} \leftarrow B_{\text{chain}}$
\STATE $S_{\text{code}}  \leftarrow$ Filter $S$ so $\sum_{s \in S_{\text{code}}}  \text{token\_count}(s) \leq B_{\text{snip}}$
\STATE $S_{\text{chain}} \leftarrow$ Filter $C$ so $\sum_{c \in S_{\text{chain}}} \text{token\_count}(c) \leq B_{\text{chain}}$
\FOR{$s \in S_{\text{code}}$ in descending score order}
  \IF{$\text{token\_count}(s) \leq B_{\text{snip}}^{\text{rem}}$}
    \STATE $p \leftarrow p \cup \{s\}$
    \STATE $B_{\text{snip}}^{\text{rem}}  \leftarrow B_{\text{snip}}^{\text{rem}}  - \text{token\_count}(s)$
    \STATE $B_{\text{rem}} \leftarrow B_{\text{rem}} - \text{token\_count}(s)$
  \ENDIF
\ENDFOR
\FOR{$c \in S_{\text{chain}}$ in descending score order}
  \IF{$\text{token\_count}(c) \leq B_{\text{chain}}^{\text{rem}}$}
    \STATE $p \leftarrow p \cup \{c\}$
    \STATE $B_{\text{chain}}^{\text{rem}} \leftarrow B_{\text{chain}}^{\text{rem}} - \text{token\_count}(c)$
    \STATE $B_{\text{rem}} \leftarrow B_{\text{rem}} - \text{token\_count}(c)$
  \ENDIF
\ENDFOR
\RETURN $p$
\end{algorithmic}
\end{algorithm}
We add snippets whole. A snippet that does not fit is skipped while smaller ones are still added. No snippet is cut.
So the template T is fixed across all experiments. It begins with a system instruction that describes the task. Next comes the issue text x. We then include the code snippets. Each snippet is prefixed with its file path and line number range. The call chains follow. Finally, we append a strict instruction to output only a unified diff.


\section{Evaluation}\label{sec:evaluation}

\subsection{Research Questions}
We aim to answer the following research questions:
\begin{itemize}
    \item \textbf{RQ1:} Does retrieval find the gold entities?
    \item \textbf{RQ2:} Does the prompt hold the gold entities, and how does this change with the prompt size?
    \item \textbf{RQ3:} Is coverage associated with resolution and how do prompt sets compare?
\end{itemize}

\subsection{Baseline}\label{sec:baseline}

To evaluate our approach, we compare it against a standard BM25 RAG baseline using the official SWEbench inference code. We retrieve 20 files and add them in rank order as long as they fit within the token budget. However, our experimental setup differs from the official leaderboard in three ways. First, we use open-weight models served with vLLM instead of APIs. Second we build on SWE-bench Verified using the same evaluation code. Third, we do not claim any leaderboard reproduction. Our goal is a controlled diagnostic study, not a competition ranking.

Beyond the BM25 baseline, we use several other comparison points to isolate the impact of our pipeline. We compare random selection order in the selection of the snippets against our handset order for the retrieved snippets and files. Finally, we compare plain prompts against line-numbered templates to see how the model uses line information.




\subsection{Metrics}\label{sec:metrics}

We evaluate our approach using three groups of metrics. First, to measure the information available in the prompt we calculate the coverage of the gold set and its \emph{recall}. We do this at three strict levels: name, definition, and edited line (\Cref{tab:levels}). Coverage changes across different prompt sizes (from 4k to 1M tokens); to measure this we compute the area under the recall curve (AUC)~\cite{manning2008ir}.

Second, we measure the actual end task performance using the SWEbench Docker harness~\cite{swebench2024}. The primary metric is the number of resolved instances out of the 500 available. An instance is resolved only if the patch applies cleanly and passes all the required tests and doesn't break any pass-to-pass tests.

Third, we classify every generated patch to understand why failures happen. We sort patches into four categories: resolved, applied but wrong, not applied, or empty. We further split the failed patches based on whether they at least touch a gold file (right file) or miss it entirely (wrong file). Also, we have complete prompts if the prompt touches all the gold entities for this instance. Otherwise, it is considered as Not complete.




\subsection{Implementation Details}\label{sec:impl_details}

We evaluate our approach on the SWE-bench Verified dataset, which contains 500 real-world instances. For all experiments, we provide the model with only the problem statement and no hints, testing prompt sizes ranging from 4k to 128k tokens (4k, 16k, 32k, 64k, and 128k tokens). 

We use two open-weight models: Qwen2.5-Coder-32B-Instruct and Qwen3.6-35B-A3B. We select this two because they present two different architectures: Qwen2.5 is a dense model where all parameters are active while Qwen3.6 is a mixture of experts model where only a sall fraction of parameters is active at a time. This lets us check our findings hold a cross different model architectures. Also theyare both among the strongest open weight code models available making them realistic choices for a single pass pipeline. We set the temperature to T=0.2 and disable the thinking mode to ensure a fair comparison across single-pass generations. 

The models are served using vLLM~\cite{kwon2023vllm} for fast inference, and all generated patches are evaluated using the official SWEbench Docker harness to ensure correctness. To account for the natural variance in LLM generation, we report two runs of each configurations to check the stability of our results.

Also, we evaluated three prompt variants : Plain(only the range of the snippet), Sparse(line number every 5 lines), and Full(line number on every line).




\section{Results and Analysis}\label{sec:results}

\subsection{RQ1: Does Retrieval Find the Gold Entities?}\label{sec:rq1}
To evaluate the effectiveness of our approach, we compare it using the symbols table that contains the majority of the symbols of the code of the repository against the gold patch given in the benchmark. The count scores are presented in Table~\ref{tab:rq1_retrieval}. As seen in the results, our approach achieves good scores in detecting the gold entities, definitions of the targeted functions, and the targeted edit lines. The issue text finds only 674 out of the 3004 gold entities. The other 2330 are implicit. A term-based retriever cannot rank a function when the issue text mentions neither its name nor its words (whether embedding-based RAG fare better is left for future work).


\noindent\textbf{Retrieval performance.}
Table~\ref{tab:rq1_retrieval} evaluates retrieval from the issue text and retrieved snippets. First, we start by matching all the words of the issue text with the symbol table, which retrieves 674 entities (503 symbols, 171 files; 22.4\% recall). These entities are the seed entities for additional retrieval. Including the definitions of these entities, quickly raises recall to 82,8\% (2,487 items). This uses 13.2 snippets on average. 

Expanding the depth of the call graph further increases recall by including indirect references. Depth~1 adds 346 items (94.3\%). Depth~2 adds a further 125 (98.5\%). Depths 3--5 together add 36. The rest of the retrieved data adds 4, giving 2,998 (99.8\%). However the retrieved items grow quickly, from 13 snippets at depth~0 to 276 at depth~2 and 540 at the end. Beyond depth 2, increasing depths adds very few extra gold items, but many distractors. 

\begin{table}[t]
\centering
\caption{Retrieval recall of gold items at each call-graph depth.}
\label{tab:rq1_retrieval}
\setlength\tabcolsep{5pt}
\footnotesize
\begin{tabular}{lrrr}
\toprule
Source & Snippets & Items & Recall \\
\midrule
Issue text only & 0     & 674     & 0.224 \\
Depth 0         & 13.2  & 2487 & 0.828 \\
Depth 1         & 104.4 & 2833 & 0.943 \\
Depth 2         & 276.2 & 2958 & 0.985 \\
Depth 3         & 381.0 & 2985 & 0.994 \\
Depth 4         & 417.9 & 2991 & 0.996 \\
Depth 5         & 423.4 & 2994 & 0.997 \\
Full retrieved snippets       & 540.4 & 2998 & 0.998 \\
\bottomrule
\end{tabular}
\end{table}

\finding{
Using the issue text finds only 22\% of the gold entities. Using the symbol table to fetch definitions raises recall to 83\%. Using the call graph raises this further, but with diminishing returns (98\% at depth 2). 
}



%

\subsection{RQ2: Does the Prompt Hold the Gold Entities?}\label{sec:rq2}

To assess the effectiveness of each key component of our approach, we conduct a study to see the impact of cutting the retrieved snippets based on different budgets(4k,16k,32k,64k, 128k, and 1M tokens) to see the difference between fitting the snippets randomly or fitting them based on our equation order. The retrieved snippets have about 1.8M tokens per instance. So only 1.6\% of snippets fit into 128k tokens and 21.2\% into 1M. So the prompt is a small selection, and the ranking decides which gold entities are included.

\begin{table}[t]
\centering
\caption{Name-level prompt recall across different prompt sizes.}
\label{tab:sweep}
\setlength\tabcolsep{3.4pt}
\small
\resizebox{\columnwidth}{!}{\begin{tabular}{lccccccc}
\toprule
Order & 4k & 16k & 32k & 64k & 128k & 1M & AUC \\
\midrule
Issue text only      & 0.224 & 0.224 & 0.224 & 0.224 & 0.224 & 0.224 & 0.224 \\
Random               & 0.331 & 0.455 & 0.513 & 0.592 & 0.686 & 0.949 & 0.492 \\
Hand-set (reference) & 0.388 & 0.614 & 0.722 & 0.821 & 0.889 & 0.984 & 0.659 \\
\bottomrule
\end{tabular}}
\end{table}

\begin{figure}[t]
\centering
\includegraphics[width=\columnwidth]{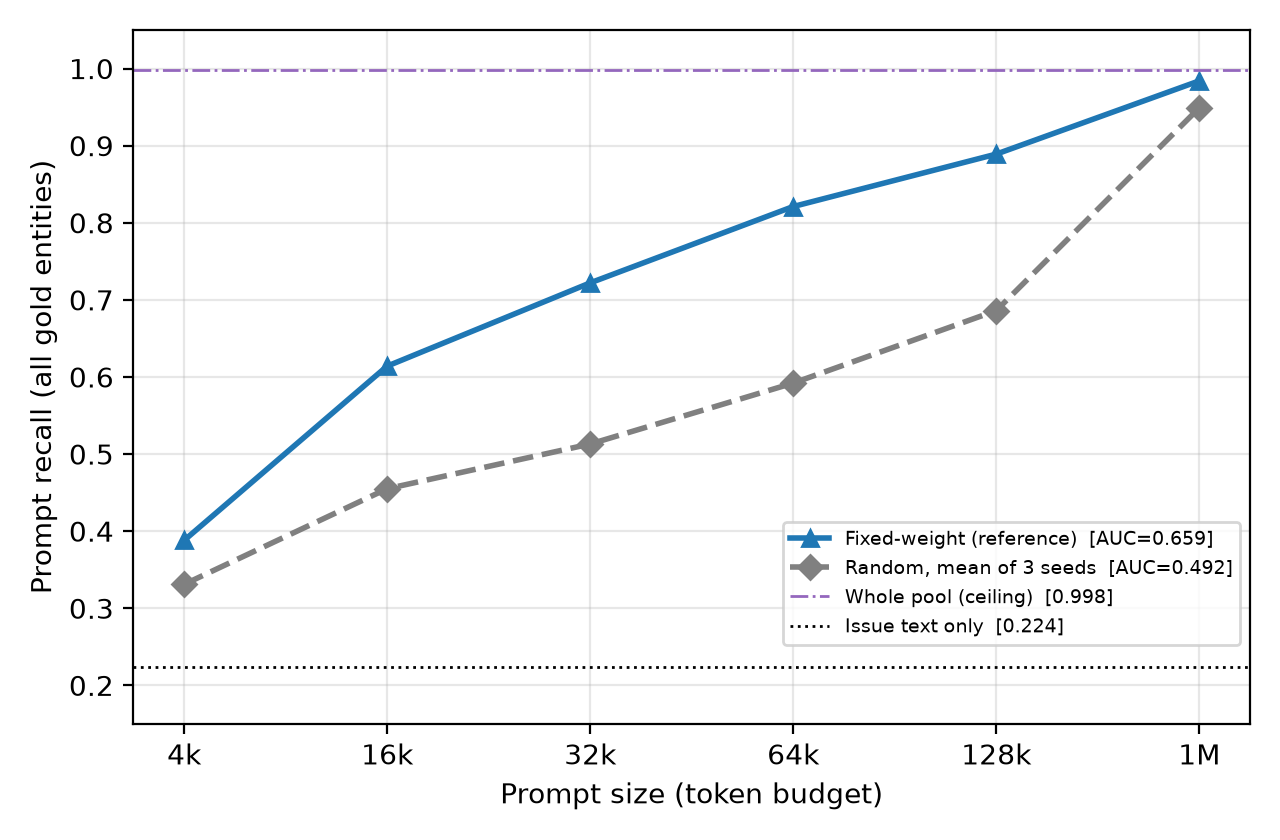}
\caption{Name-level prompt recall vs token budget for random vs. hand-set ranking. The x-axis is on a log scale.}
\label{fig:sweep}
\end{figure}


\noindent\textbf{Ranking vs random selection.}
As shown in the table~\ref{tab:sweep} and the figure~\ref{fig:sweep}, at 4k tokens the handset order holds 38.8\% of the names of the gold entities (random: 33.1\%). At 128k tokens, it still misses 11.1\% of the gold entities' names. So the ranking beats the random at all sizes.

\noindent\textbf{Name, definition and edit line recall.}
Beyond the occurrence of an entity name, we measure recall at the definition level (is an entity's definition included in the prompt?), and at the line edit level (are the actual lines to be edited included in the prompt?). Table~\ref{tab:gap} gives the recall percentage of each type (name, definition, line) at each prompt size. We can clearly see that there is a significant gap. At 4k tokens, the gap is 17.8\% points. It is 29.7\% points at 32k tokens and 29.6\% at 64k tokens. It falls to 19.2\% points only at 128k tokens. That's why relying only on name-level evaluation gives an inflated view of the prompt recall between 32k tokens and 64k tokens.


\begin{table}[t]
\centering
\caption{Prompt coverage of gold items (code only).}
\label{tab:gap}
\setlength\tabcolsep{4pt}
\footnotesize
\begin{tabular}{lcccc}
\toprule
 & \multicolumn{2}{c}{Names (\%)} & & \\
\cmidrule(lr){2-3}
Size & Issue + code & Code only & Definitions (\%) & Edited lines (\%) \\
\midrule
4k   & 39 & 25 &  9 &  7 \\
16k  & 61 & 56 & 29 & 29 \\
32k  & 72 & 70 & 40 & 40 \\
64k  & 82 & 81 & 50 & 51 \\
128k & 89 & 88 & 60 & 69 \\
\bottomrule
\end{tabular}
\end{table}

\noindent\textbf{Repository Variance.}
The coverage averages also hide large differences across repositories. For astropy, the hand-set 32k prompt holds 65\% of the edit lines on average. For Django, it holds only 28\%. This is because Django is a much larger repository with a deeper call graph. This suggests that our information limit is highly repository-dependent.

\finding{
Imposing a token limit affects recall. Our approach and ranking outperform both a random baseline and issue-text recall at all token budgets. Achieving high definition and edit-line recall is harder than name-based recall.
}




\subsection{RQ3: Is Coverage Associated with Resolution?}\label{sec:rq3}

Coverage is only useful if it is associated with a correct patch. Here we test that link on 500 instances of the SWE-bench Verified benchmark. The prompts used are the prompts coming from the handset order of section ~\ref{sec:rq2}, so this is an observational check and not a method comparison. Finding an association does not necessarily mean causation.

\begin{table}[t]
\centering
\caption{Resolution rates based on prompt completeness at 32k. ''Complete'' means all gold entities at that level are in the prompt. ''Not'' means at least one is missing.}
\label{tab:acc_levels}
\setlength\tabcolsep{4pt}
\footnotesize
\begin{tabular}{lcccc}
\toprule
 & \multicolumn{2}{c}{Qwen2.5-Coder-32B} & \multicolumn{2}{c}{Qwen3.6-35B-A3B} \\
\cmidrule(lr){2-3}\cmidrule(lr){4-5}
Level & Complete & Not & Complete & Not \\
\midrule
Name, issue $+$ code & 21/273 & 0/227& 48/273 & 4/227 \\
Name, code only      & 20/262 & 1/238 & 47/262 & 5/238 \\
Definition           & 11/101 & 10/399 & 22/101 & 30/399 \\
edited line            & 20/245 & 1/255 & 46/245 & 6/255 \\
\bottomrule
\end{tabular} 
\end{table}

\noindent\textbf{Completeness and resolution.}
Table~\ref{tab:acc_levels} shows the resolution rate of plain prompts based on whether they hold all the necessary code at 32k for Qwen2.5 and Qwen 3.6. Each cell shows the number of resolved bugs divided by the total number of prompts. A prompt is marked as ''Complete'' if it holds every gold entity at that specific level, and ''Not Complete'' if it misses even a single entity. For example, in the Edit line row for Qwen3.6, when the prompt includes the exact lines to change, the model resolves the bug 18.8\% of the time. When those lines are missing, the success rate drops to just 1.9\%. This strong association shows that seeing the exact edit line appears important for success. However, if we look closely at the Complete columns, we see that even with perfect edit line coverage, the model still fails over 80\% of the time. This confirms that providing the right code is necessary, but the model must still reason correctly to write the patch.

\begin{table}[t]
\centering
\caption{Patch outcomes for every plain-prompt run.}
\label{tab:fail}
\setlength\tabcolsep{3pt}
\footnotesize
\resizebox{\columnwidth}{!}{\begin{tabular}{llrrrrrr}
\toprule
 & & & \multicolumn{2}{c}{Applied, not resolved} & \multicolumn{2}{c}{Did not apply} & \\
\cmidrule(lr){4-5}\cmidrule(lr){6-7}
Model & Size & Resolved & right file & other file & right file & other file & Empty \\
\midrule
\multirow{3}{*}{Qwen2.5}
 & 4k   & 12 & 42  & 35 & 82  & 41  & 288 \\
 & 16k  & 16 & 118 & 61 & 128 & 61  & 116 \\
 & 32k  & 21 & 147 & 92 & 112 & 62  & 66 \\
\midrule
\multirow{5}{*}{Qwen3.6}
 & 4k   & 19 & 74  & 95 & 197 & 115 & 0 \\
 & 16k  & 52 & 113 & 91 & 155 & 89  & 0 \\
 & 32k  & 52 & 125 & 88 & 151 & 84  & 0 \\
 & 64k  & 51 & 155 & 88 & 136 & 70  & 0 \\
 & 128k & 54 & 175 & 82 & 141 & 48  & 0 \\
\bottomrule
\end{tabular}}
\end{table}

\noindent\textbf{Qualitative analysis of failed patches.}
Table~\ref{tab:fail} classifies every outcome. We manually inspect 50 applied but unresolved patches from Qwen3.6. In 34 cases: the model targets the correct function but modifies the wrong variable. In 11 cases: the model correctly identifies the file and function but applies a patch that fixes a nearby, unrelated bug. In 5 cases, the model hallucinates an API or variable that does not exist in the repository. This confirms that holding the gold entity is not enough. The model must also understand the reasons why it fails. A larger context window increases the chance that the model finds the right file. It does not guarantee that the model reasons correctly about the edit line. On the other hand, by looking at the Not Complete examples, the model infers the edit from the surrounding context. This suggests that the model can occasionally bridge a small gap.


\noindent\textbf{The impact of line numbers.}
To address the issue of the location header addressed by the model based on the range of the snippets, we did two other experiments other than the plain prompts, which are the full numbered prompts and the sparse numbered prompts. The full numbered prompts is add numbers to each line of the snippet. And the sparse numbered prompts add the line number every 5 lines the number of the line so it would be easier for the model to give the header location for the modified, targeted edited lines in the patch. We find that line numbers help the model anchor its diff. Without line numbers, the model often miscounts the surrounding context and outputs a diff with the wrong line range. The patch fails to apply. With line numbers, the model correctly identifies the target lines. The model's reasoning about the bug is not necessarily better. It is just better at formatting the output.

\noindent\textbf{Comparison with BM25.}
We also compare our hand-set ranking (Plain) against a standard BM25 baseline (like it is implemented on SWE-bench Verified scaffold). As shown in Table~\ref{tab:two_runs}, our method clearly outperforms BM25 when the token budget is very tight. At 4k tokens, our Plain method resolves 12 instances for Qwen2.5 compared to only 8 for BM25. For Qwen3.6, our method resolves 19 instances compared to 15 for BM25. This happens because BM25 retrieves entire files which simply cannot fit into a small 4k window, while our snippet-level ranking chooses the most relevant code. At larger budgets (64k, 128k), BM25 becomes more competitive with the Plain approach, but the Sparse and Full still have the edge. Note that these larger budgets come with necessary higher costs. Finally, we observe some degree of variation across the two runs, but not excessively so.


\begin{table}[t]
\centering
\caption{Resolved instances across two runs (run 1 / run 2).}
\label{tab:two_runs}
\setlength\tabcolsep{4pt}
\footnotesize
\resizebox{\columnwidth}{!}{\begin{tabular}{llccccc}
\toprule
Model & Prompt set & 4k & 16k & 32k & 64k & 128k \\
\midrule
\multirow{4}{*}{Qwen2.5}
 & Plain  & 12 / 13 & 16 / 15 & 21 / 21 & --- & --- \\
 & Sparse & 14 / 15 & 20 / 20 & 17 / 17 & --- & --- \\
 & Full   & 13 / 12 & 21 / 21 & 26 / 26 & --- & --- \\
 & BM25   &  8 / 8  & 17 / 15 & 12 / 13 & --- & --- \\
\midrule
\multirow{4}{*}{Qwen3.6}
 & Plain  & 19 / 18 & 52 / 47 & 52 / 51 & 51 / 51 & 54 / 51 \\
 & Sparse & 37 / 30 & 47 / 48 & 60 / 51 & 61 / 65 & 80 / 82 \\
 & Full   & 32 / 34 & 55 / 60 & 65 / 63 & 77 / 78 & 70 / 77 \\
 & BM25   & 15 / 17 & 51 / 46 & 55 / 47 & 63 / 67 & 71 / 63 \\
\bottomrule
\end{tabular}}
\end{table}

\finding{
Complete prompts are resolved much more often than the others, but even the best level resolves at most 21.7\% of the complete prompts. Most failures are patches that do not apply or that touch the wrong file. Line-numbered templates help Qwen3.6 but not Qwen2.5. 
}






\section{Discussion}\label{sec:disc}

\noindent{\textbf{The diagnostic as a performance proxy.}} We notice that prompt recall seems to be a leading indicator for final bug-repair performance. Notably, \Cref{tab:acc_levels} shows that complete prompts are much more likely to lead to a successful bug fix than incomplete ones. While this deserves more study, this is promising, as this would allow faster and cheaper experimentation cycles using prompt recall as a proxy for final performance, with fewer confirmatory runs involving LLMs.

\noindent\textbf{Design Choices and Feature Engineering.}  Our features are 
tied to Python's syntax and naming conventions. In our pipeline, we made two distinct choices for feature weights: for entity and snippet ranking, we set the weights by hand to keep the pipeline fast and interpretable. We also tried L2 logistic regression to fit the weights, but did not obtain promising results yet. Since the L2 logistic fit reaches 67.4\% name-level recall at 32k tokens against 72.2\% for the hand-set weights. 


\noindent\textbf{Insights from failure analysis.}
In our qualitative analysis, we observed that even when the model had the correct function, it often modified the wrong variable or branch. This single pass suggests that the cause of failure is either that the model is missing the exact edit line or that it struggles to reason correctly when surrounded by irrelevant code. We do not claim this holds for all instances, but it highlights that providing the right code is necessary but not sufficient.

\noindent\textbf{Limitations of static analysis.} 
Our pipeline relies on static ASTs, and SCIP. This is fast and deterministic, but has limitations. For example Python can pass functions as arguments and call them dynamically. The AST cannot resolve these indirect calls, nor does it see calls made via \texttt{getattr} or \texttt{exec}.

\noindent\textbf{Generalizability to other languages.} 
We study Python, which has a relatively simple syntax and a well-defined AST. We expect our findings to transfer to other statically typed languages like Java or C++. In fact, the symbol table and call graph are even more reliable in these languages because dynamic dispatch is less common. On the other hand, we would need to adapt our manual features to the naming conventions of other languages. 


\subsection{Threats to Validity}

\noindent\textbf{Internal validity.}
We wrote the features and handset order after inspecting the data. This means they are a reference point, not a neutral baseline, because they reflect human intuition for code retrieval.

\noindent\textbf{External validity.}
We study one benchmark (SWE-bench Verified), one programming language (Python), and two models (Qwen2.5 and Qwen3.6). Verified is a public benchmark, which raises the possibility that it is included in the pretraining data of these models. This could augment the resolution rates.

\noindent\textbf{Construct validity.}
Our reference entities (gold entities) are extracted from the reference patch (gold patch). A prompt can hold an entity name without holding the code needed to fix it. This is why we report strict definition and edit-line coverage. Also, Right file means the patch touched a reference file (gold file), not that it touched the correct lines.




\section{Related Work}

\noindent\textbf{Bug fixing and program repair.} Automated program repair ~\cite{goues2019automated} uses tests as a reference. It includes search-based ~\cite{legoues2012genprog}, template-based ~\cite{kim2013par}, learning-based ~\cite{tufano2019nmt,sequencer2019}, and LLM-based ~\cite{xia2023apr} strategies. For this task SWEbench~\cite {swebench2024} and its Verified subset ~\cite{openai2024swebenchverified} gathered real repository issues. 

\noindent\textbf{Agent-based and single-pass pipelines.}
SWE-agent ~\cite{sweagent2024}, AutoCodeRover~\cite{autocoderover2024}, codeR~\cite{coder2024}, and SWE-RL~\cite{swerl2025} use execution feedback or learning over many steps. Single-pass or few-call pipelines such as Agentless~\cite{agentless2024} and SWE-Fixer~\cite{swefixer2025} separate localization from repair. They use several candidate patches to reduce retrieval errors. We use one prompt, one patch, and a fixed model.

\noindent\textbf{Repository-level context.}
RepoCoder~\cite{repocoder2023} retrieves iteratively. GraphCoder~\cite{graphcoder2024}, and RepoGraph~\cite{repograph2024} structure retrieval with code graphs. Aider~\cite{gauthier2024aider} uses a symbol index. RepoScope~\cite{reposcope2026} predicts callees by call chain prediction over a structural graph. However, its task is function completion, not full repository bug fixing. RLPG~\cite{rlpg2023} learns which repository context to put in a prompt. RepoBench~\cite{repobench2024} and CodeRAGBench~\cite{coderagbench2024} score retrieval and generation separately. These works measure the end task or the retrieval rank. We follow the gold entities through every stage of context construction and add strict coverage levels.

\noindent\textbf{Context compression and selection.}
Prompt compressors such as LLMLingua~\cite{jiang2023llmlingua}, LongLLMLingua~\cite{jiang2024longllmlingua}, selective context~\cite{li2023selective}, and LngCodeZip~\cite{shi2025longcodezip} shorten a prompt after its content is chosen. Compression reduces tokens after selection. We study selection itself.




\section{Conclusion and Future Work}\label{sec:concl}

Single pass bug fixing is much cheaper and faster than agent based systems, but how well does it actually work in practice?
Our diagnostic study on SWE-bench Verified shows that retrieval can be effective: our approach that leverages static analysis recovers up to 99.8\% of the gold entities. However the context window is the real constraint. At a standard 32k token budget, the prompt keeps only 40\% of the exact edit lines that have to be modified by the gold patch. We found a strong association between complete edit-line coverage and successful resolution. If the model does not see the line it needs to change, it rarely fixes the bug. More generally, prompt recall appears to be a good proxy for bug-fixing performance. If this is confirmed, this could simplify experimental cycles.



For future work, we propose changing the retrieval ranking from name-oriented to edit-line-oriented. Instead of relying on name mentions, we can define the exact lines that need to be modified from the gold patch given by the SWE-bench Verified benchmark. Beyond this, we hope to see future studies test this pipeline on agent-based systems and evaluate other programming languages like Java and C++.




\bibliographystyle{IEEEtran}   
\bibliography{bibliography}

\end{document}